# Regional Language and Artificial Intelligence in the Era of Digital Transformation

## Position Paper on the Future of Regional Language Research

Network for *Regional Language and Artificial Intelligence*

This position paper is the outcome of an interdisciplinary scoping workshop that brought together representatives of German regional language research, digital linguistics, and AI research. Supported by the Volkswagen Foundation, the Scoping Workshop took place from August 27 to 29, 2025, at Herrenhausen Palace in Hannover. Thirty-five scholars participated in discussions on the theme “Artificial Intelligence and Regional Identity – The Potential of Dialectology in the Age of Digital Transformation.” During the workshop, they established the Network for Regional Language and Artificial Intelligence. Its members are the authors of this position paper.

# Overview

**Point of Departure**

The rapid development of AI technology in recent years offers substantial innovation potential for research on regional varieties of German. At the same time, the field bears responsibility for ensuring the representation of regional language in the digital space. Digital transformation confronts the field with three overarching development objectives.

**Development Objectives**

1 — Leverage the potential of AI
2 — Represent cultural diversity
3 — Shape digital transformation

**Position Paper**

The position paper defines the field’s **development objectives** (Ch. 1) and, through an **assessment of the current situation** (Ch. 2), outlines which prerequisites and framework conditions for using AI-based methods are currently in place. The **challenges** and desiderata identified on this basis (Ch. 3) lead to central **guiding principles** (Ch. 4) that serve the development objectives. Finally, the concrete **recommendations** (Ch. 5) present measures for advancing regional language research.

**Guiding Principles**

- Provide high-quality FAIR regional language data
- Expand field-specific infrastructure and interconnect it sustainably over the long term
- Institutionalize knowledge transfer through collaborations between regional language research and AI research
- Promote dual skills development among students and researchers in regional language research
- Shape the transformation of one’s own research culture toward Open Science
- Engage dialect speakers through participatory approaches
- Actively help to shape discourse on regional language and AI
- Assume social responsibility by contributing the field’s expertise on regional languages to relevant public debates
- Pursue sustainability in resource use

**Intended Audience**

The position paper is addressed to the scholarly community engaged in research on regional varieties of German, along with relevant associations, infrastructure providers, and funding organizations.

**Case Studies**

Three case studies from the areas of data processing, data analysis, and data generation illustrate the use of AI in regional language research. Potential benefits and risks are discussed, and perspectives are outlined.

# Contents

# 1 Introduction: Point of Departure and Objectives

The digital transformation of recent years, together with the profound changes currently brought about by AI systems—especially text- and speech-based large language models (LLMs and SpeechLLMs)—confronts variationist linguistics, and regional language research in particular,[1] with a dual challenge. On the one hand, this transformation opens up new methodological possibilities; on the other, it poses substantial challenges. The rapid development of powerful artificial intelligence (AI)[2] methods has fundamentally expanded the possibilities for generating, processing, and analyzing textual and acoustic language data in a relatively short time. For a field that has traditionally relied on empirical data collection, resource-intensive data preparation, well-founded qualitative and quantitative analyses, careful contextualization, and nuanced interpretation, this development represents both a methodological turning point and the need for continuous critical reflection in everyday research practice. The established expertise in the documentation, analysis, and interpretation of linguistic diversity must be preserved, actively expanded, methodologically extended, and transferred into new contexts. In this respect, regional language research can play a leading role for other subdisciplines of linguistics (and beyond), as it necessarily addresses questions of linguistic variation beyond processes of linguistic standardization and normalization.

At the same time, digital transformation opens up new research and application domains in which insights from regional language research can make substantial contributions—for example, by supporting the development of AI systems that are sensitive to language variation and linguistic varieties, and thereby helping to make cultural identity visible in digital spaces or in strengthening social participation. The close interconnection between language and identity is particularly evident here. Dialects and regional varieties carry cultural identity and expressions of regional belonging. If such data are not recognized, analyzed, or generated with sufficient accuracy by AI systems, pressing questions arise as to how authenticity, diversity, and the complex social dimensions of language can be preserved. One resulting problem is the following: while widely used standard languages—including English, Chinese, and Spanish, and German—are supported by extensive digital resources and are therefore well represented in the training data and capabilities of AI systems, low-resource languages and under-resourced regional varieties remain marginalized. This underrepresentation affects not only smaller national languages such as Estonian, Slovenian, or Hungarian, but also, in particular, all regional varieties such as dialects or regional accents. A key reason for this underrepresentation is the limited availability of training data, both in quantity and in quality. As a consequence, a central component of linguistic and cultural diversity remains invisible in the digital spaces.

[1] In this position paper, regional language research refers to the entire field concerned with regional varieties, both past and present. Its objects of study range from local base dialects, understood as traditional language varieties, to regionally widespread accents and areal variation within the standard language. In addition to the regional speech forms found in the German-speaking areas of Central Europe, this perspective encompasses all extraterritorial German-speaking regions. We thus refer to what constitutes regional language research in the narrower sense: the study of spatially bound variation in German in all its manifestations. Relevant disciplines include, in particular, German linguistics and its subfields of regional language research, dialectology, and sociolinguistics, as well as computational linguistics, corpus linguistics, phonetics, and other specialized subdisciplines, as addressed, for example, in DFG subject group 1.14.

[2] The term “artificial intelligence” is used in a broad sense in accordance with the definition of the DFG and also includes established methods such as machine learning (ML) and text and data mining (TDM) (cf., for example, the funding program “Data Corpora for Artificial Intelligence”).

Against this backdrop, three overarching objectives emerge for regional language research, aimed at technological innovation through AI, their societal relevance, and the need for critical reflection.

### Objective 1 — Harnessing the Potential of AI:

Regional language research is increasingly using AI-based technologies to make digital research workflows more efficient and create new opportunities for knowledge production.

### Objective 2 — Representing Cultural Diversity:

Regional language research takes responsibility for ensuring the accurate and authentic representation of regional linguistic and cultural identities in AI systems and their language outputs, thereby reflecting the diversity of German.

### Objective 3 — Shaping Digital Transformation:

Regional language research actively contributes its expertise to research-policy discussions and broader public debates on the use of AI in research and everyday life, helping to shape digital transformation in academia and society sustainably and in line with societal values.

The aim of this position paper is to provide **an assessment** of the field’s current position in relation to these objectives. How can regional language research effectively integrate AI-based technologies into its research practices in order to gain new methodological, empirical, and theoretical insights? In what ways can regional language research contribute its disciplinary expertise to science-policy and broader public debates on the digital transformation in order to shape these debates in a critical and constructive manner? How does engagement with AI transform the self-conception, methods, and societal role of regional language research?

This assessment of the current state of the field identifies **the challenges, desiderata, and developmental goals** currently facing regional language research. In response, the position paper sets out a series of **guiding principles** and action-oriented **recommendations**. These are addressed to a range of stakeholders: researchers and educators working in the broad field of regional language research, related and collaborating disciplines, including computational linguistics and computer science (see footnote 1); disciplinary associations, research institutions and funding bodies, and science-policy stakeholders.

# 2 Positioning

## 2.1 Research Data

Research on regional varieties of German draws on an extensive and heterogeneous body of data spanning more than 200 years of disciplinary research. These data include audio recordings (e.g., from linguistic atlas and language-documentation projects), textual materials (e.g., text collections, social media corpora), structured text data (e.g., dictionaries, grammars, databases from field surveys and online questionnaires), and images (e.g., language maps, scans of questionnaires). The potential of these data for AI-enabled research lies in their extensive spatial, temporal, and sociocultural coverage: they provide insights into both historical developments and the current dynamics of language change. They also document regional linguistic forms and structures that can function as markers of speakers’ regional identities. Their heterogeneity and multidimensionality make them valuable resources for computational modeling of linguistic variation. For AI-based applications, however, both sufficient data volume and high data quality are essential. Standardized data formats, consistent metadata, and high-quality annotations are indispensable for ensuring comparability and reusability across diverse regional language varieties. This highlights a pressing problem: despite their considerable potential, regional language research data are not yet available at the scale or quality required for AI-based applications.

The key shortcomings in the availability and usability of regional language research data are clear: the incomplete digitization of analog data and materials; complex legal requirements and uncertainties, particularly in relation to legacy collections; insufficient or inconsistent data annotation; inadequate normalization and standardization of existing digital data; and limited implementation of the FAIR principles (Findable, Accessible, Interoperable, and Reusable). What is needed are large-scale FAIR datasets that are carefully curated and documented, legally compliant, and clearly licensed for access and reuse. This includes the digitization and processing of legacy collections, the systematic collection of everyday speech, comprehensive metadata creation and curation, and open licensing. Without a substantial increase in the volume of high-quality datasets that comply with the FAIR principles, regional language research will continue to play only a marginal role in AI applications.

Data must be made available under open licenses and made AI-ready through transparent and interoperable processes of curation, preparation, and dissemination. At the same time, copyright, privacy rights, and personality rights must be protected, while the rights of data subjects to digital self-determination and data sovereignty in relation to commercial actors must be safeguarded. Only if established Digital Humanities standards and best practices are applied to regional language research data can these data be effectively used in AI applications and support the fuller representation of regional linguistic variation.

## 2.2 Tools

AI-based tools and models have the potential to automate core workflows in regional language research to a considerable extent, including data digitization, curation, analysis, and generation. On the one hand, this could increase the efficiency and cost-effectiveness of research processes; on the other, it could open up new avenues for discovery.

A wide range of AI-based tools is already available for linguistic research. ASR systems and toolkits such as Whisper and Kaldi have proven effective for automatic speech recognition, a key task in the field. Annotation and alignment tools such as WebMAUS and Prodigy support the segmentation and annotation of linguistic data, while models such as BERT and SBERT support a range of tasks in linguistic analysis. LLMs are also increasingly used for classification tasks involving (standard-)language data.

Available models include open-weight models that can be deployed in data-protection-compliant environments at university computing centers, as well as proprietary models provided by commercial vendors, typically accessed via application programming interfaces (APIs). Fully open models—providing access not only to model weights but also to training data, training code, and documentation—remain rare. Specialized applications and collaborative research platforms further complement this ecosystem.

These tools provide a strong foundation. However, they have generally been developed and trained primarily on standard-language data. The same limitation applies to systems for optical character recognition and automated transcription. To meet the needs of regional language research, such tools must be systematically adapted to regional varieties. Training data must systematically represent linguistic variation so that language models can account for regional diversity. In addition, new methods and approaches are needed that can represent language use in a variation-sensitive manner even under conditions of limited data availability.

The most significant gaps remain in areas that are particularly important for regional language research: semantic and pragmatic analysis, prosodic annotation and phonetic analysis, as well as accurate transcription and annotation. Further shortcomings concern the automation of routine tasks, data interoperability, and the availability of standardized metadata. As a result, the analytical accuracy of existing tools remains limited, particularly for dialects that are underrepresented in current training data.

Key challenges include adapting existing tools to regional language data, building balanced, diverse, and representative training corpora, and establishing shared standards for data formats, annotation, and metadata. Without these measures, the comparability of results will remain limited, and the full potential of these tools cannot be realized.

In addition, appropriate evaluation methods and benchmarks must be developed to assess both overall performance on regional language data and specific capabilities. These include, for example, the extent to which generated text appropriately reflects a target regional variety and the ability of language models to capture fine-grained geographical variation. Furthermore, tools, code, training data, and documentation of their composition and provenance must be made available through sustainable, collaborative, and data-protection-compliant infrastructures and practices. This is essential to ensure their long-term use and further development and to foster methodological innovation.

Priority should be given not only to developing new tools, but also to systematically adapting existing open-weight models and open-source tools. This depends on the availability of suitable training data that represent regional linguistic variation. Open access to the field’s core linguistic datasets is essential for developing language models capable of representing regional variation. This, in turn, requires close, trust-based collaboration among researchers—not only within regional language research, but also with AI researchers and computational linguists.

## 2.3 Infrastructure

Digital research infrastructures available to regional language research now provide a substantial and increasingly robust foundation. Archives, data centers, and digital repositories form core infrastructure for collecting, preserving, archiving, and making linguistic resources accessible (e.g., AGD, LinguRep, ARCHE, and REDE). For example, through its participation in the Text+ consortium of the German National Research Data Infrastructure (NFDI), the research data infrastructure supporting regional language research is integrated into the broader Digital Humanities infrastructure landscape in Germany. Comparable infrastructures are available in Austria and Switzerland through their respective national CLARIN consortia, while Eurac Research provides relevant infrastructure and expertise in South Tyrol.

Although these infrastructures are already well established, continued development and expansion are needed to meet the evolving needs of research. They must be designed for interoperability throughout, supported by standardized metadata and interoperable interfaces, and connected to other research infrastructures, including interdisciplinary ones. This requires the systematic standardization of data formats and metadata, the implementation of interoperable interfaces, and integration into broader digital research infrastructures. The development of regional language models also requires access to high-performance computing resources. Closer integration of field-specific infrastructures, resources, and standards with European research infrastructures such as CLARIN ERIC, the European Open Science Cloud (EOSC), and the Open Science Framework (OSF) would further enhance international visibility and collaboration, while also improving access to funding opportunities under Horizon Europe.

The effective use of these infrastructures, however, depends on researchers’ awareness of the available repositories and services, as well as on their willingness to use them actively. Research data can support the further development of AI tools only if they are made available in accessible and interoperable formats, together with appropriate documentation and licenses. To facilitate this, legal and technical advisory services must be established, and standards for the documentation, management, and publication of research data must be communicated clearly and made readily accessible. The publication of source code and scripts together with the underlying primary linguistic data must become standard practice. This, in turn, requires a shift in disciplinary culture towards greater sharing and transparency.

Furthermore, the expansion of infrastructure must not create an additional environmental burden. The storage, preservation, and provision of data in repositories, as well as computational processing in high-performance computing centers, can substantially increase the resource demands of research. Environmentally sustainable and energy-efficient solutions are therefore essential.

In summary, digital infrastructures for regional language research are diverse and operational, but their full potential can be realized only if they are further developed, expanded, and interconnected through standardization, interoperability, and collaboration. New initiatives, such as the Academy Center for Digital Lexicography, proposed by Germany’s Federal Ministry of Research, Technology and Space (BMFTR) as part of its High-Tech Agenda, are promising.

## 2.4 Competencies

As an empirical discipline, regional language research has developed a strong orientation towards data-driven research methods over the past two decades. This development has been accelerated by the adoption of digital analytical methods from adjacent fields, including computational linguistics/natural language processing (NLP), phonetics, sociolinguistics, and geography. Statistical analysis and other quantitative approaches are now part of the established methodological repertoire of regional language research.

By contrast, methodological expertise in AI remains limited across the field. Even basic knowledge of natural language processing is not yet widespread. What is needed is greater openness to these methods within the field, as well as their integration into German linguistics curricula and field-specific training pathways.

Conversely, in computational linguistics, where such methodological expertise is routinely taught, regional language research and regional linguistic variation have so far played only a subordinate role. Computer science curricula do not generally include foundational training in linguistics. As a result, interdisciplinary collaboration is often characterized by unevenly distributed and fragmented expertise.

The sustainable integration of AI-based methods requires the integration of complementary forms of expertise—not only through interdisciplinary collaboration, but also through integrated training opportunities within higher education. Targeted funding schemes to strengthen data literacy among early-career researchers, together with the establishment of data literacy centers in German-speaking countries, already provide valuable support, albeit in isolated and time-limited forms.

Alongside the acquisition of new digital competencies, the maintenance of established disciplinary expertise—particularly dialectological expertise in regional language research—remains indispensable. It is essential for ensuring precise linguistic analysis and the critical evaluation of AI-based results. The increasing automation of research processes through AI methods carries the risk that researchers and students may acquire only a rudimentary understanding of key linguistic analytical procedures, potentially leading to an erosion of linguistic expertise. Content on regional linguistic variation, and dialectology in particular, must therefore remain a core component of German linguistics and linguistics curricula.

Across the relevant disciplines, engagement with foundational issues in the philosophy of science is necessary in order to develop nuanced, critical, and precise positions in societal and science-policy debates on the opportunities and challenges associated with AI methods.

## 2.5 Collaborations

To date, collaboration between regional language research and AI research, including computational linguistics, has remained largely limited to individual initiatives. Such collaboration has depended primarily on the individual commitment and professional networks of researchers. Institutionally supported forms of collaboration—such as the creation of special interest groups or partnerships between scholarly associations in linguistics and computer science—remain uncommon.

The VarDial workshop series demonstrates the value of such networking. Running for more than a decade, it focuses on NLP-based methods for the analysis of dialects and is held annually in conjunction with the Annual Meeting of the Association for Computational Linguistics (ACL). Nevertheless, VarDial remains an exception. Comparable forms of collaboration still need to be established, and corresponding methodological perspectives need to be integrated more systematically into the work of relevant scholarly associations and into conference programs; so far, this has occurred only in a few cases (e.g., ICLaVE 13).

Interdisciplinary collaboration benefits not only regional language research but also AI research and computer science, since linguistic variation and linguistic dynamics pose central theoretical and methodological challenges for AI research.

Collaboration is required not only within academia, but also with the wider public and, in particular, with speakers of dialects and regional varieties. Citizen science offers an established approach to research that promotes public participation in knowledge production, quality assurance, and dissemination. It can thereby enable meaningful public involvement and co-creation in matters of societal relevance.

In regional language research, members of the public have traditionally contributed to the collection of language data. Dialogue between researchers, dialect associations, and interested members of the public is well established in many contexts. However, projects that systematically involve the public in research processes and debates, extending beyond data collection to include the analysis and evaluation of language data, remain at an early stage of development. Meaningful and sustained public involvement requires online platforms that are tailored to the knowledge, skills, and needs of intended participant groups. Traditional dialectological workflows, tools, and resources are often not readily accessible or comprehensible to non-specialist audiences.

Stronger collaboration is also needed with science-policy stakeholders. There is a widespread public misconception that AI methods will replace researchers or render their work obsolete. Rather, the development and application of AI methods in regional language research must be grounded in and critically guided by disciplinary expertise. This is essential to ensure the accurate and authentic representation of regional linguistic variation and to foster acceptance among speakers of regional varieties. Regional language research must therefore engage proactively in policy discussions and public debates on AI.

## 2.6 Funding and Institutionalization

Research funding organizations have responded to the digital transformation of research and scholarship by establishing targeted funding schemes, thematic priorities, and networks that support infrastructure development, training, and research in the Digital Humanities. Germany appears to be more advanced in this regard than, for example, Austria or Switzerland, where comparable funding programs for Digital Humanities research in the humanities have not yet been established.

Regional language research already makes active use of relevant national funding opportunities (e.g., German funding initiatives by the DFG or BMFTR). At the same time, current funding conditions limit the development of sustainable, long-term infrastructure for research data management, collaboration, and skills development. Infrastructure funding is generally time-limited. In Germany, neither the National Research Data Infrastructure (NFDI) nor Data Literacy Centers (Datenkompetenzzentren) have secured long-term funding, while dedicated funding schemes of the DFG provide support for only two years.

Such short funding periods, particularly where they offer no prospect of continuation, are poorly suited to building long-term expertise and sustainable research data management structures or to retaining suitably qualified staff in academic research. For dialects and other under-resourced linguistic varieties, this problem is even more acute than for standard languages. Eligibility criteria further restrict access to these funding opportunities. For example, the DFG funding initiative “Artificial Intelligence” is open only to Emmy Noether Program groups and Research Units. The DFG’s LIS funding programs generally require substantial institutional co-funding and the involvement of libraries or archives—requirements that many researchers and institutions are unable to meet.

What is currently lacking, above all, are accessible, low-barrier funding schemes that enable researchers to build AI-related expertise, pursue collaborations, prepare research data for AI-based applications, and make those data available in accordance with relevant disciplinary and technical standards. This need is all the more pressing in light of declining core funding for universities.

In addition, dedicated funding schemes for citizen science projects are needed to support meaningful public participation. For example, speakers of dialects and regional varieties could play a more active role in the collection, curation, and evaluation of linguistic resources, as well as in debates on the representation of regional linguistic variation in AI-generated language. Surveys on regional language and identity indicate that members of the public are highly willing to participate. However, such involvement requires substantial staff time and institutional support from researchers and research institutions. It therefore requires dedicated funding instruments that go beyond existing formats, such as the Citizen Science Award of the Agency for Education and Internationalisation (OeAD) in Austria, university seed grants, and project-based funding schemes such as the DFG’s Public Relations Module in Germany.

The absence of comprehensive institutional support is also shaped by cultural policy in different countries and constituent states, such as the German federal states. This has resulted in an uneven funding landscape. While some countries and constituent states provide institutional support for dialect preservation and, in some cases, enshrine it as a state objective, sustained support for regional identity is entirely absent elsewhere. This unevenness is further reinforced by legal and policy frameworks. Low German is recognized as a regional language under the European Charter for Regional or Minority Languages and is therefore covered by specific protection provisions. No comparable status or protection applies to High German varieties.

## Case Study 1: A Pipeline for Processing Audio Recordings

**Background**: Phonetic analysis of the sound systems of regional varieties is a core component of basic research. It provides insights into vowel spaces, phonemic distinctions, and patterns of phonetic variation and change. Such analysis requires large-scale corpora of spoken regional varieties. However, the manual processing of hundreds of hours of audio recordings is rarely feasible.

**Use of AI**: AI-based pipelines can substantially increase the efficiency of this work. Speaker diarization, near-standard and phonetic transcription, time-aligned segmentation, and additional annotation can be performed automatically, providing a basis for further analysis. Models such as Whisper have set new standards, but their performance remains limited for dialectal data. Research-oriented alternatives, such as CrisperWhisper, as well as implementations using Hugging Face tools and environments, offer opportunities to model regional varieties more accurately, use local high-performance computing facilities, and thereby safeguard data protection and digital sovereignty. By curating training data linguistically and evaluating system outputs analytically, researchers in regional language research can actively contribute to the development of AI tools and enrich collaboration with AI research through linguistic assessment, methodological expertise, and interpretation of results.

**Potential**: The benefits extend well beyond reducing technical workload. Automating routine tasks allows researchers to focus more fully on substantive analysis and enables the more strategic deployment of student assistants. AI systems can identify fine-grained dialectal features and patterns that may be difficult to detect consistently in manual processing, thereby providing a foundation for speech-recognition models that extend beyond standard-language data. AI-supported workflows can make it possible to create corpora at a scale and level of annotation that would otherwise be difficult to achieve.

**Requirements and Risks**: Risks arise from limited transparency and control over analytical algorithms. In addition to imprecise or erroneous segmentation, there is a risk that incorrect AI-generated classifications may be adopted without adequate verification or that dialectal features may be artificially generated or “hallucinated.” Transparent evaluation, the combination of automated methods with human oversight, and infrastructures that comply with data protection requirements are therefore essential. Such an approach can provide the basis for a central, secure platform for creating and maintaining large-scale language corpora. It supports the development of innovative language technologies while also contributing to the preservation of cultural diversity.

# 3 Challenges and Desiderata

The assessment of the current state of the field has identified the following core problems that hinder the achievement of regional language research’s overarching objectives:

## Availability of Research Data and Infrastructures

- Insufficient research data in terms of quantity, representativeness, and quality
- Inadequate implementation of the FAIR principles in existing language data
- Underrepresentation of regional varieties in existing language models
- Insufficient adaptation of existing tools and infrastructures to regional linguistic varieties, along with a lack of dedicated benchmarks
- Legal uncertainties concerning data protection and licensing in the publication of research data
- Lack of sustainable long-term funding structures

- In Austria and Switzerland in particular, a lack of dedicated funding schemes for infrastructure projects

### Collaboration and Skills Development

- Limited systematic collaboration between regional language research and AI research
- Unevenly distributed expertise across regional language research, computational linguistics, and AI research
- Lack of integrated training formats
- A disciplinary culture that remains insufficiently open and transparent, with limited practices of sharing, collaboration, experimentation, and risk-taking
- Lack of interdisciplinary scholarly associations, networks, and exchange formats

### Participation in Public and Policy Debates

- Limited engagement by researchers in policy discussions, science-policy debates, and broader public debates on AI
- Lack of systematic involvement of civil society in research processes
- Limited science communication on AI-based research in regional language research
- Lack of dedicated funding schemes for participatory research, particularly citizen science projects that involve members of the public in research processes and debates

These challenges and needs give rise to a set of **guiding principles** for regional language research. They provide a framework for the field’s further development and identify the conditions necessary to achieve its overarching objectives: harnessing the potential of AI, representing cultural diversity, and shaping digital transformation.

# 4 Guidelines

### High-Quality FAIR Data

Sustainable collaboration between regional language research and AI research depends on access to extensive, high-quality regional language data. This requires the consistent implementation of the FAIR principles: data must be findable, accessible for scholarly use, interoperable, and reusable. **The guiding principle is therefore not merely to make data available, but to curate them in accordance with international Digital Humanities standards so that they** **are sustainable and can be used directly as training and evaluation data, including benchmarks, for AI applications.**

### Data Sovereignty

When regional language data are made available, copyright, privacy, and personality rights must be safeguarded—especially in relation to commercial actors, which often do not disclose their training data adequately. Science-policy and legal initiatives that facilitate the legally secure publication and reuse of data should be supported and taken into account. **The guiding principle is to enable the most open licensing possible while safeguarding copyright and personality rights**.

### Licensing and Conditions of Use

Open-data strategies are central to scientific innovation. At the same time, the use of AI systems requires responsible governance of data access and reuse. A tension arises between the openness required by the FAIR principles and the need to protect data against uncontrolled commercial exploitation. This tension can be addressed only through transparent, unambiguous, and technically and legally robust licensing practices. **The guiding principle is to adopt licenses that facilitate scholarly reuse to the greatest possible extent while establishing clear, machine-readable conditions of use that protect sensitive language data from inappropriate use in proprietary AI applications.**

### Regional Language Models

From the perspective of speakers, dialects and other regional varieties must be represented authentically in language models. This requires language models that capture and make visible the distinctive characteristics of regional linguistic varieties. Existing tools must be systematically adapted, and new models must be developed. **The guiding principle is to combine linguistic expertise with technological innovation.**

### Infrastructure

Infrastructures must be made AI-ready. Existing infrastructures provide a robust foundation but remain only partly compatible with AI applications. This requires systematic adaptation to AI-based research, including the provision of data through application programming interfaces (APIs), connections to broader research infrastructures, and access to high-performance computing resources. Equally important are competence centers that provide guidance on legal frameworks, best practices, and technical standards. **The guiding principle is to** **expand and consolidate existing infrastructures over the long term so that they remain reliable, sustainable, and innovative.**

### Collaboration

Regional language research and AI research must collaborate on an equal footing. The challenges involved can be addressed only jointly. Such collaboration includes joint workshops, interdisciplinary research projects, reciprocal skills transfer, and the establishment of durable institutional interfaces. **The guiding principle is to sustain knowledge transfer, combine complementary expertise, and open up new fields of research through institutionalized collaboration.**

### Dual Skills Development

Linguistic expertise and AI-related competencies must be brought together. Regional language expertise provides an indispensable foundation; without AI-related competencies, however, it risks losing relevance in the digital space. Conversely, AI expertise without linguistic knowledge can produce superficial and distorted results. **The guiding principle is to foster dual skills development: to maintain and strengthen disciplinary training in regional language research, particularly dialectology, while systematically building AI-related expertise among researchers and students.**

### Disciplinary Culture

Open Science must serve as an overarching guiding principle. An inclusive disciplinary culture is based on transparency, the open provision of data, tools, and results, and shared learning—including learning from unsuccessful projects. Such contributions must receive greater recognition in academic career paths. Experimentation, risk-taking, the testing of new approaches, and the creation of spaces for innovation must be encouraged and rewarded. **The guiding principle is to move beyond a purely results-oriented approach towards a process-oriented research culture grounded in transparency and collective learning.**

### Civil Society

The public[3] must be recognized as a partner. Regional language is not only a subject of scholarly research but, above all, a matter of cultural practice.

[3] In this position paper, “public” or “civil society” is understood—following the definition of the German Federal Ministry for Economic Cooperation and Development—as a more specific subset of the “public”: “Civil society encompasses the full range of civic engagement within a country, for example through clubs, associations, and diverse initiatives and social movements. It includes

Associations, schools, regional initiatives, and interested members of the public are key bearers and multipliers of dialectal diversity. Their involvement can strengthen the oversight, legitimacy, and societal impact of AI technologies. **The guiding principle is to regard civil society not merely as an audience or data source, but as a partner in research processes through participation, co-design, and dialogue.**

### Public Debates

Disciplinary expertise must be visible in debates on AI. Only if regional language research contributes the cultural dimension of language to these debates can the marginalization of regional identities in technology-driven developments be prevented. The guiding principle is to participate actively in public and policy debates on AI, thereby establishing linguistic diversity as a cultural value and recognizing it as a resource for digital transformation.

### Responsibility

Researchers must contribute their linguistic expertise to public debates on the opportunities and risks of digital transformation. A critical and differentiated discussion of the capabilities and limitations of AI methods is essential to developing realistic assessments and to providing a basis for socially appropriate and legally sound action. **The guiding principle is to contribute individual experience and expertise actively and responsibly within academic self-governance, disciplinary infrastructures, science policy, and broader public debate.**

### Sustainability

The responsibility of regional language research also extends to social and environmental sustainability. The effort, costs, and natural resources involved must be proportionate to the expected benefits of the technologies being developed. Relevant decisions should be based on informed and balanced processes of deliberation. **The guiding principle is to pursue research practices that prioritize sustainability and the responsible use of resources.**

---

all activities that are neither profit-oriented nor dependent on party-political interests.” (own translation, https://www.bmz.de/de/service/lexikon/zivilgesellschaft-14976, 12/2025).

# Case Study 2 — Detecting Grammatical Patterns in Texts

**Background**: Regional linguistic variation results from historical processes of language change in interaction with linguistic and extralinguistic factors. Identifying and classifying complex grammatical patterns in large, heterogeneous text corpora and tracing their historical development can provide insights into the cognitive, communicative, and social processes that form part of regions’ cultural histories.

**Use of AI**: To date, corpus-linguistic analyses across regions and historical periods have often been impractical because of the volume of data and the diversity of linguistic structures involved. AI-supported methods can help systematically identify regional patterns in morphology and syntax and quantify their development over centuries. However, their use often requires specialized technical expertise. AI-based analytical systems and models can support the research process as a whole, from formulating complex search queries and checking for errors to post-annotation, pattern detection, and classification. Such systems must integrate existing tools and enable the selection of appropriate methods, making linguistic research more efficient and accessible while ensuring that researchers retain control over and validate the results.

**Potential**: AI-based methods can facilitate the efficient identification of previously undetected patterns and structures in large datasets. This can generate new insights into linguistic variation and change and make highly specialized analyses more accessible to researchers without extensive technical expertise. In addition to advancing linguistic research, these methods can enhance the visibility of regional identities and provide accessible pathways to language as cultural heritage. For AI research, historical language data present particular challenges and offer valuable case studies for the development of analytical and classification methods.

**Requirements and Risks**: The development of such AI systems requires high-quality, richly annotated training data that adequately represent diverse linguistic landscapes. In addition to open formats, interoperability, and appropriate technical infrastructure, tool development requires close collaboration between researchers in AI and regional language research. Key risks concern the validity and reliability of results, which will be crucial to the acceptance of these methods within the field.

# 5 Recommendations for Key Stakeholders

Drawing on these guiding principles, the following recommendations are addressed to stakeholders in different areas of action and with differing roles.

## 5.1 Recommendations for Scholarly Associations in Regional Language Research

1. Initiate collaborations with scholarly associations in computer science, computational linguistics, and the Digital Humanities, and establish cross-disciplinary Special Interest Groups to institutionalize interdisciplinary exchange.
2. Appoint Open Science officers or establish dedicated sections to promote a shift in disciplinary culture.
3. Organize workshops on Open Data and shared tasks as part of conferences to strengthen Open Science within the research community.
4. Establish tool repositories and methodological resource archives to support skills development and knowledge transfer.
5. Represent the field’s interests in science-policy bodies, including with regard to data sovereignty and the protection of privacy, personality rights, and copyright. In doing so, take account of the field’s specific requirements in order to help establish appropriate legal frameworks for FAIR data access and reuse.
6. Develop communication formats on AI and regional language research in order to contribute actively to public and policy debates on AI and its relevance for research and society.

## 5.2 Recommendations for Infrastructure Institutions and Associations

1. Establish central services that inform the disciplinary community about AI-related infrastructures, resources, standards, and services, and that provide guidance on technical and legal issues in order to improve information exchange within the field.
2. Curate FAIR research data in collaboration with the disciplinary community and make them available on a long-term basis as training and evaluation data.
3. Support researchers in curating and preparing research data for publication as FAIR data.

4. Expand, further develop, and interconnect research data repositories to ensure the long-term availability of the necessary infrastructure.
5. Clarify data protection issues and develop transparent licensing models to establish clear conditions for data publication and safeguard data sovereignty.
6. Develop standardized metadata schemas for spatially referenced research data to connect existing resources through interoperable systems.
7. Index regional language data collections in national and international catalogs to ensure cross-border discoverability.
8. Collaborate with AI centers to provide structured access to computing resources for the development and application of nonproprietary language models.
9. Advocate for climate-friendly energy supplies for universities and AI centers in order to support resource-efficient research.
10. Provide continuing education opportunities, including training courses and materials, to support skills development and strengthen support for early-career researchers.

## 5.3 Recommendations to Funding Bodies

1. Design accessible, multi-year funding schemes for the FAIR preparation of language corpora and research data—for example, by waiving requirements for institutional matching funds—to broaden and simplify access to funding.
2. Establish medium-term funding schemes for catalytic infrastructure projects that explicitly support the initial creation of new language corpora and data collections, thereby providing a viable foundation for future data infrastructures.
3. Establish funding schemes for regional AI initiatives to accelerate the development of variation-sensitive language models.
4. Provide permanent funding for discipline-specific data centers to ensure the long-term archiving of and access to data in repositories.
5. Expand AI centers with high-performance computing resources and provide appropriate staffing for services and training, enabling researchers to access AI technologies.
6. Establish dedicated citizen-science funding schemes to support the systematic and sustainable involvement of members of the public in research processes.

## 5.4 Recommendations to Editors of Disciplinary Publications

1. Open traditional linguistics publication venues to more strongly digital-methodological and transdisciplinary contributions at the interface of regional language research and information technology / computational linguistics.
2. For publications, consistently require supplementary materials (specification of training data, AI model versions, prompts, source code/repositories, etc.) so that AI methods can be independently examined, replicated, and further developed.
3. Issue calls for special issues on AI applications in regional language research and on replication studies in order to increase exchange and transparency.
4. Create publication opportunities for studies with negative results to strengthen methodological exchange and innovative capacity.

## 5.5 Recommendations for Review and Decision-Making Bodies

1. Develop evaluation standards that recognize transparency, reproducibility, Open Science, and interdisciplinarity as key dimensions of scholarly performance in regional language research.
2. Recognize data and methods development in academic CVs in order to appropriately value contributions to Open Data.
3. Prioritize funding for projects that provide FAIR data in order to improve the quantity and quality of data available to the field.
4. Support collaborative projects that strengthen transdisciplinary research.

## 5.6 Recommendations for Researchers

1. Develop projects to digitize elicitation materials and source materials, such as questionnaires, dictionary citations, and grammars, thereby making existing analog research data digitally accessible.
2. Prepare research data for AI-based applications and deposit them in repositories, contributing to the adequate representation of regional linguistic variation through diverse datasets.
3. Identify core datasets in regional language research and prepare them as AI-ready reference corpora to provide essential training data.
4. Collaboratively develop regional language models (see Section 5.3, Recommendation 3), for example by adapting pretrained models, to tailor AI-based tools to specific needs and ensure the appropriate representation of regional linguistic variation:

a. Short term: Collaboratively develop and publish initial prototypes of regional language models for individual regions, making methodological advances available quickly.
   b. Medium term: Expand LLM prototypes for selected regions to progressively develop larger language models.
   c. Long term: Initiate the development of an integrative, multimodal language model for German regional varieties that is sensitive to variation and language change, and develop targeted measures for its implementation.
5. Actively build interdisciplinary networks and establish coordinating offices to support sustained collaboration among researchers from different fields.
6. Pursue international collaborations to integrate researchers without access to infrastructure funding into existing initiatives and infrastructures, participate in international developments, and make data collections available through these channels.
7. Investigate the effects of AI-generated language on the development and evaluation of regional markers and stereotypes in order to document and analyze the dynamics of language use and evaluation.
8. Actively use and critically reflect on new AI-based methods, thereby making their potential and limitations visible.
9. Contribute individual experience and expertise to academic governance structures and public debates in order to support differentiated and reflective assessments of AI use.
10. Actively initiate collaborations with civil society to increase public participation in AI-based research on regional linguistic variation.
11. Develop activities and AI-based exhibits together with cultural practitioners, and present them at public exhibitions, festivals, and fairs to increase the visibility of AI applications relevant to regional linguistic variation.
12. Use AI applications in a needs-based and resource-efficient manner: prioritize established, energy-efficient NLP methods for routine tasks and deploy large AI models only where they offer clear qualitative added value.

## 5.7 Recommendations to Instructors

1. Embed core Open Science principles in university teaching and examination regulations, making transparent and open data practices standard elements of student work.
2. Integrate AI methods and applications into linguistics courses to foster reflective competencies and critical thinking.
3. Conduct replication studies with students to build data literacy and promote an open disciplinary culture.
4. Collaborate with AI researchers to develop integrated training formats and teaching materials that support the acquisition of both linguistic and AI-related competencies.
5. Develop teaching materials on regional language and AI for schools to support knowledge transfer into secondary education.

## Case Study 3 — Making Dialects Understandable

**Background**: As interregional communication becomes increasingly prevalent, local base dialects are losing importance in many contexts. Because dialects are often no longer transmitted within families, dialect proficiency is declining among parts of the population. As a result, elements of public communication and historically established points of reference—such as dialect literature, letters from earlier generations, and house, field, and street names—are becoming inaccessible to many people. This can limit access to local knowledge, reduce the intelligibility of public spaces, and weaken regional and cultural ties as well as opportunities for social participation. At the same time, such sources are an important part of collective memory and can contribute to an identity-forming democratic public sphere.

**Use of AI:** Translation tools for dialects could make regional-language texts accessible to people without dialect proficiency and enable standard-language texts to be rendered in selected dialects. Their development requires language models that can capture and represent the regional characteristics of dialects across their geographic distribution. Training data may include existing survey data, dictionary and grammar data, and parallel texts. Additional relevant data must be systematically identified, curated, and made available.

**Potential**: Making dialects translatable—and thus more accessible to non-speakers—could open up a broad range of applications beyond academic research. Possible uses range from the scholarly analysis of dialectal expression and its sociocommunicative functions to applications in private, administrative, and educational contexts. Historical documents, including charters, could be made more accessible, and the language of earlier generations could become more readily understandable. Such tools could also support dialect learning and reproduction and, particularly in linguistic enclave communities, enhance the visibility and relevance of dialects as resources for community identity.

**Requirements and Risks**: The quality of dialect language models depends on the quality, quantity, representativeness, and granularity of their training data. To support the training and continued refinement of models, these data should be made available as openly and transparently as possible, subject to legal and ethical constraints. Identifying and preparing potential training data also requires robust optical character recognition (OCR) and handwritten text recognition (HTR) methods. The scope and composition of the training data must be clearly documented to support context-sensitive outputs and enable their critical evaluation. If a model generates archaic dialect forms derived from historical training data rather than contemporary usage, this may reduce user acceptance. Guidelines are also needed for handling legally or ethically sensitive content. Although responsibility for model quality assurance rests with researchers, this work can benefit substantially from the expertise of dialect speakers, who can contribute to the evaluation of training data and model outputs, for example through citizen-science projects.

# 6 Conclusion

Regional language research faces a dual challenge in the era of digital transformation: it must preserve and further develop its established expertise in documenting, analyzing, and interpreting linguistic diversity while also harnessing the potential of AI. This position paper demonstrates that key challenges—from the curation of high-quality research data and the adaptation of existing tools to the development of sustainable infrastructures, skills, and funding structures—have yet to be adequately addressed. At the same time, regional language research can make an indispensable contribution to shaping digital society responsibly.

The guiding principles and recommendations set out in this paper are organized around three overarching development goals:

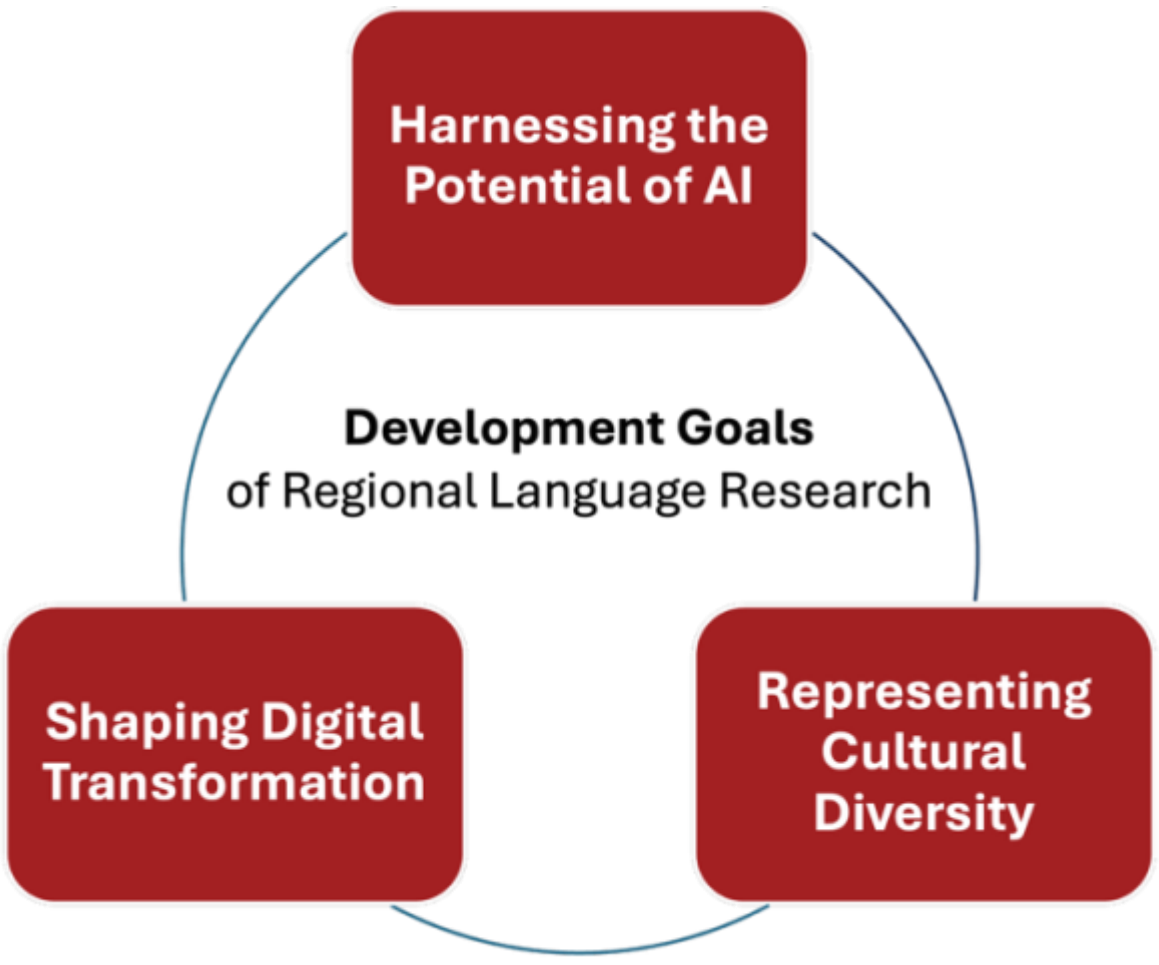

Figure 1. Development Goals of Regional Language Research

Looking ahead, regional language research must actively fulfill its role as a bridging field between linguistic expertise, technological innovation, and societal responsibility. Open, high-quality data collections, models adapted to regional linguistic realities, and transparent procedures provide the foundation for this work. Equally important are collaborations—both interdisciplinary collaborations with AI research and partnerships with civil society, which must be recognized as a partner in the collection, evaluation, and use of linguistic data.

The case studies presented in this position paper illustrate the innovative potential of AI, whether in the automated processing of spoken language, the analysis of complex grammatical structures, or the translation of dialect texts. At the same time, they highlight associated risks, including questions of authenticity, biases in training data, limited transparency, and dependence on proprietary systems. A forward-looking approach to AI applications in regional language research therefore requires trust, which can be fostered only through cross-disciplinary standards, transparent and traceable procedures, critical evaluation, and sustainable infrastructures.

Against this backdrop, the outlook is both challenging and promising. By combining linguistic expertise with technological innovation and societal responsibility, regional language research can become a model field for a reflective approach to artificial intelligence. It can contribute not only to scholarly knowledge production, but to the visibility of cultural diversity in the digital space and, in turn, to digital participation, cultural identity, and social cohesion.

# Artificial Intelligence in Regional Language Research: Trust and Reservations

Debates on the use of AI methods in regional language research are marked by ambivalence. On the one hand, AI applications offer new opportunities to increase efficiency, promote standardization, and generate new insights. On the other, they raise substantial concerns about social fairness, regional identity, scientific and methodological transparency, and sustainability. Regional language data are particularly sensitive, as their use may affect authenticity, cultural identity, and scientific integrity. Trust in AI methods, together with informed and critical reflection on their use, is therefore not a peripheral technical issue but a central prerequisite for their acceptance and long-term value.

## Authenticity

The outputs of AI systems must be reviewed by experts. Generative outputs must not be treated uncritically as original or primary data. Involving speakers of regional varieties and civil-society actors is essential to fostering acceptance and legitimacy. Without such review and participation, the credibility of AI-based research is at risk.

## Bias vs. Balance

Training data must be balanced across regions and social groups and should adequately represent language use in its situational and historical contexts. Underrepresentation and the reproduction of stereotypical patterns can undermine legitimacy and further marginalize regional varieties.

## Explainable AI

Black-box models are often ill suited to the generation of scientific insight. Methods and training data should be as transparent, explainable, and reproducible as possible. If researchers and users cannot understand or verify how an AI-generated result was produced, their willingness to rely on such results is likely to decline.

## Data Sovereignty

Dialect data constitute cultural heritage. Their use must be legally compliant, transparent, and governed by the research community rather than by commercial actors. Data sovereignty must be safeguarded. The appropriation of data by commercial actors and the dominance of proprietary systems raise concerns about data protection, power asymmetries, and dependencies.

**Reproducibility**
Results must be stable, verifiable, and preserved over the long term. If models produce nonreproducible outputs or change unpredictably through updates, scientific work is impeded.

**Sustainability**
Measures that conserve resources should be supported—for example, making high-quality training data available to achieve strong benchmark performance more efficiently and developing smaller, more specialized models. Tailored methods and models can enable resource-efficient research. Environmental considerations must be incorporated into evaluation and decision-making.

Trust is built through open standards, transparent evaluation, and a critical approach to proprietary and commercial systems. AI must not dictate research agendas; rather, it must be used responsibly within clearly defined normative frameworks. Regional language research must actively address the EU AI Act’s requirements for data quality, documentation, and transparency in order to ensure compliance and strengthen eligibility for funding under European programs. At the same time, the field requires tailored solutions that respect cultural specificities and take equal account of the interests of research, education, and civil society.

# 7 Members of the Network Regional Language and Artificial Intelligence

- Prof. Dr. Hans **Boas**, UT Austin College of Liberal Arts
- Dr. Magnus **Breder Birkenes**, National Library of Norway
- Prof. Dr. Daniel **Braun**, Marburg University
- Prof. Dr. Anne **Breitbarth**, Ghent University
- Prof. Dr. Caroline **Döhmer**, University of Luxembourg
- PD Dr. Christoph **Draxler**, LMU Munich, Institute of Phonetics and Speech Processing
- Dr. Lisa **Dücker**, Marburg University, Research Center Deutscher Sprachatlas
- Prof. Dr. Sophie **Ellsäßer**, University of Osnabrück
- Prof. Dr. Michael **Elmentaler**, Kiel University, Department of German Studies
- Dr. Robert **Engsterhold**, Marburg University, Research Center Deutscher Sprachatlas
- Prof. Dr. Stephanie **Evert**, Friedrich-Alexander University Erlangen-Nuremberg
- Prof. Dr. Hanna **Fischer**, Marburg University, Research Center Deutscher Sprachatlas
- Lisa M. **Gerlach**, Philipps Marburg University, Research Center Deutscher Sprachatlas
- PD Dr. Alexander **Geyken**, Berlin-Brandenburg Academy of Sciences and Humanities
- Prof. Dr. Anja **Hasse**, University of Zurich
- Prof. Dr. Sarah **Ihden**, University of Rostock
- Prof. Dr. Felicitas **Kleber**, Saarland University
- Mareike **Krause**, Marburg University, Research Center Deutscher Sprachatlas
- Prof. Dr. Alfred **Lameli**, Marburg University, Research Center Deutscher Sprachatlas
- Prof. Dr. Adrian **Leemann**, University of Bern
- Prof. Dr. Alexandra N. **Lenz**, University of Vienna / Austrian Academy of Sciences
- Dr. Nathalie **Mederake**, Marburg University, Research Center Deutscher Sprachatlas

- Dr. Georg **Oberdorfer**, Marburg University, Research Center Deutscher Sprachatlas
- Prof. Dr. Barbara **Plank**, LMU Munich
- Prof. Dr. Christoph **Purschke**, University of Luxembourg, Department of Humanities
- Dr. Manuel **Raaf**, Bavarian Academy of Sciences and Humanities
- Prof. Dr. Stefan **Rabanus**, University of Verona
- Prof. Dr. Yves **Scherrer**, University of Oslo
- Dr. Thomas **Schmidt**, linguisticbits.de / University of Duisburg-Essen
- Prof. Dr. Beat **Siebenhaar**, Leipzig University
- PD Dr. Ingo **Siegert**, Otto von Guericke University Magdeburg
- Nico **Urbach**, Marburg University, Research Center Deutscher Sprachatlas
- Ella **Wissenbach**, Marburg University, Research Center Deutscher Sprachatlas
- Prof. Dr. Christian **Zimmer**, TU Dortmund University

## Contact the Network

Research Center Deutscher Sprachatlas (DSA)
Marburg University
Pilgrimstein 16, 35037 Marburg
dsa@uni-marburg.de
www.dsa.info

# 8 Abbreviations

| | |
| --- | --- |
| ACL | Association for Computational Linguistics, https://www.aclweb.org/ |
| AGD | Archive for Spoken German, The Leibniz Institute for the German Language (IDS), https://agd.ids-mannheim.de/ |
| AI | artificial intelligence |
| API | application programming interface |
| ARCHE | A Resource Centre for the HumanitiEs, https://arche.acdh.oeaw.ac.at/ |
| ASR | automatic speech recognition |
| BMFTR | Federal Ministry for Research, Technology and Space of Germany, https://www.bmftr.bund.de |
| CLARIN | Common Language Resources and Technology Infrastructure, https://www.clarin.eu |
| DFG | German Research Foundation, https://www.dfg.de/ |
| DH | Digital Humanities |
| DSA | Research Center Deutscher Sprachatlas, https://dsa.info |
| EOSC | European Open Science Cloud, https://open-science-cloud.ec.europa.eu/ |
| EU | European Union, https://european-union.europa.eu/ |
| FAIR | Findable, Accessible, Interoperable, Reusable, https://www.go-fair.org/fair-principles/ |
| HTR | handwritten text recognition |
| ICLaVE | International Conference on Language Variation in Europe, https://iclave13.ch/ |
| LinguRep | Linguistisches Repositorium, DSA, https://lingurep.dsa.info/home |
| LIS | Scientific Library Services and Information Systems, https://www.dfg.de/en/research-funding/funding-opportunities/programmes/infrastructure/lis |
| LLM | large language model |
| ML | machine learning |
| NFDI | National Research Data Infrastructure (Germany), https://www.nfdi.de/ |
| NLP | natural language processing |
| OCR | optical character recognition |
| OeAD | Austria’s Agency for Education and Internationalisation, https://oead.at/de/ |
| OSF | Open Science Framework, https://osf.io |
| REDE | regionalsprache.de, https://www.regionalsprache.de/ |
| TDM | text and data mining |
| VarDial | Workshop on NLP for Similar Languages, Varieties, and Dialects, https://aclanthology.org/venues/vardial/ |